\documentclass{article}
\usepackage{microtype}
\usepackage{graphicx}
\usepackage{subfigure}
\usepackage{booktabs}
\usepackage{multirow}
\usepackage{amsmath}
\usepackage{amssymb}
\usepackage{pifont}
\usepackage{xcolor}
\usepackage{colortbl}
\usepackage{xspace}

\usepackage{hyperref}

\usepackage[accepted]{mlsys2025}
\makeatletter\renewcommand{\Notice@String}{}\makeatother
\usepackage[capitalize,noabbrev]{cleveref}

\newcommand{\sysname}{ScaleShift\xspace}
\newcommand{\trtllmgen}{trtllm-gen\xspace}

\newcommand{\cmark}{\ding{51}}
\newcommand{\xmark}{\ding{55}}
\newcommand{\circnum}[1]{\ding{\the\numexpr201+#1\relax}}

\newcommand{\nvfp}{NVFP4\xspace}
\newcommand{\eFM}{E4M3\xspace}
\newcommand{\eFiveM}{E5M2\xspace}
\newcommand{\eTwoM}{E2M1\xspace}
\newcommand{\ueEight}{UE8M0\xspace}

\makeatletter
\g@addto@macro{\UrlBreaks}{\do\-}
\makeatother

\makeatletter
\renewcommand\paragraph{\@startsection{paragraph}{4}{\z@}{0pt}{-1em}{\normalsize\bf}}
\makeatother

\begin{document}

\twocolumn[
\mlsystitle{ScaleShift: Shifting Block Scales to Accelerate Decode Attention on NVFP4 KV Caches}

\begin{mlsysauthorlist}
\mlsysauthor{Bosung An}{snu}
\mlsysauthor{Donghwee Son}{snu}
\mlsysauthor{Jae-Joon Kim}{snu}
\end{mlsysauthorlist}

\mlsysaffiliation{snu}{Seoul National University, Seoul, Republic of Korea}

\mlsyscorrespondingauthor{Jae-Joon Kim}{kimjaejoon@snu.ac.kr}

\mlsyskeywords{NVFP4, KV cache quantization, decode attention, Blackwell, tensor cores, LLM serving}

\vskip 0.3in

\begin{abstract}
Attention during large language model (LLM) decoding reads the entire KV cache at every step, limiting long-context serving performance. On datacenter Blackwell GPUs, serving engines now use 4-bit NVFP4 KV caches to reduce HBM footprint and traffic. Yet we find that decode attention with these caches is no longer memory-bound and fails to fully utilize the available bandwidth. 
Our analysis of the \trtllmgen decode attention kernel used by serving engines reveals that faster KV cache reads expose two bottlenecks on the streaming multiprocessors: dequantization and softmax.
Dequantization requires every key and value to pass through registers before reaching the Tensor Cores. Softmax maintains a running maximum, requiring cross-warp reductions and repeated rescaling of the intermediate output and running sum.
We present \sysname, which restructures attention computation to address both bottlenecks.
To eliminate this register-mediated dequantization path, \sysname feeds raw FP4 keys and values directly into mixed-precision MMAs and applies block scales to per-block partial results and attention probabilities rather than individual key and value elements. To eliminate running-maximum updates, it uses a fixed maximum and prevents exponential overflow with a power-of-two scale that adjusts the representable range. 
On B200, \sysname accelerates decode attention by up to 1.50$\times$ over \trtllmgen using the same NVFP4 format, achieving up to 93\,\% of peak memory bandwidth. We integrate \sysname into vLLM and evaluate it on three models. It accelerates decoding steps by up to 1.23$\times$ and improves end-to-end throughput by 1.15$\times$ on a decode-heavy workload, with accuracy comparable to \trtllmgen on reasoning and long-context benchmarks. The code is available at \url{https://github.com/bosungan/ScaleShift}.

\end{abstract}
]

\printAffiliationsAndNotice{}

\section{Introduction}
\label{sec:intro}

Large language models (LLMs) are increasingly served with long contexts. Chain-of-thought reasoning~\cite{wei2022cot} and agentic workloads~\cite{yao2023react} lengthen the context a model must keep. Recent open models support contexts of up to 128K tokens~\cite{grattafiori2024llama3,yang2025qwen3}, and some even support up to a million~\cite{yang2025qwen251m}. In full-attention models, every decoding step reads the keys and values of all previous tokens. The KV cache grows linearly with the context and therefore increases the memory footprint and decoding latency of long-context serving. Two complementary developments address this burden: KV cache quantization in software and larger and faster high-bandwidth memory (HBM) in hardware.

On the software side, KV cache quantization research continues to lower the bit width, from 4-bit caches in FlexGen~\cite{sheng2023flexgen} to 2-bit caches in KIVI~\cite{liu2024kivi}, Kitty~\cite{xia2026kitty} and OSCAR~\cite{zhou2026oscar}. Serving engines have followed this trend. vLLM~\cite{kwon2023vllm}, SGLang~\cite{zheng2024sglang} and TensorRT-LLM~\cite{nvidia2023trtllm} first adopted 8-bit FP8 KV caches and now support 4-bit NVFP4 KV caches on datacenter Blackwell GPUs. On the hardware side, HBM capacity and bandwidth have grown from 80\,GB at 2.0\,TB/s on the A100~\cite{nvidia2020a100} to 180\,GB at 7.7\,TB/s on the B200~\cite{nvidia2025b200}. Blackwell thus brings sub-byte KV cache and advanced HBM together in production systems.

\begin{figure}[!t]
\vskip 0.1in
\begin{center}
\centerline{\includegraphics[width=\columnwidth]{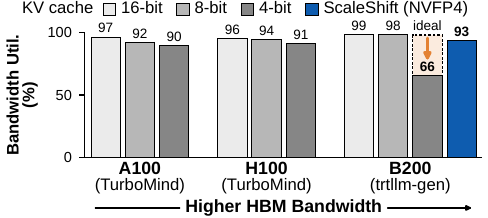}}
\caption{Bandwidth utilization of decode attention at batch 16 and 256K context with 32 query / 8 KV heads / 128 head dimension. Each bar is the decode attention kernel optimized for its GPU and KV cache width, from TurboMind~\cite{zhang2025turbomind} on A100 and H100 and from \trtllmgen on B200.}
\label{fig:lineage}
\end{center}
\vskip -0.35in
\end{figure}

However, we uncover a critical issue in this combination, where decode attention fails to speed up in proportion to the bytes saved. This limitation appears in the decode attention kernel for NVFP4 KV caches in \trtllmgen~\cite{nvidia2026trtllmgen}, the highly optimized kernel collection used by major serving engines on datacenter Blackwell GPUs. As \cref{fig:lineage} shows, decode attention reads 16-bit, 8-bit and 4-bit KV caches near peak bandwidth on A100, H100 and B200, except for the NVFP4 cache on B200, where bandwidth utilization drops sharply and the 4-bit cache delivers far less speedup than its traffic reduction would suggest.

To understand this gap, we analyze this kernel in detail (\cref{sec:motivation}). Our analysis reveals that the faster KV cache reads no longer hide the work on the streaming multiprocessors (SMs), exposing dequantization and softmax as the two bottlenecks. We further identify the source of each cost. The cost of dequantization lies in its dataflow, not its arithmetic. The kernel already dequantizes four FP4 values to FP8 with a single fused instruction, but doing so on the CUDA cores still moves every key and value from shared memory into registers and then into tensor memory before the Tensor Cores can read it. The other bottleneck is softmax, which is expensive because it maintains a running maximum. Each block of keys is split across several warps, so finding its maximum requires a cross-warp reduction. Whenever the running maximum increases, the intermediate output and running sum must also be rescaled. Reducing the KV cache bit width alone is therefore insufficient, and realizing its performance potential requires addressing both bottlenecks.

We present \sysname, a decode attention kernel for NVFP4 KV caches on datacenter Blackwell GPUs that restructures the attention computation to remove both bottlenecks. Our first key idea is to remove the dequantization dataflow through mixed-precision MMAs. \sysname feeds raw FP4 keys and values directly from shared memory into these MMAs with the FP8 queries and probabilities. It applies the block scales not to each element but to the per-block partial results of $QK^\top$ and to the probabilities. To eliminate running-maximum updates, \sysname builds on a fixed softmax maximum~\cite{hong2024flashdecodingpp,vfa2026}. 
However, a fixed maximum alone cannot prevent the exponentials from overflowing. Our second key idea is to move the range FP8 can represent with a power-of-two scale instead of moving the maximum. \sysname scales down the exponentials for storage, and the Tensor Cores restore the scale through their block-scaling input.
Softmax thus requires neither the cross-warp maximum reduction nor the rescaling of the intermediate output and running sum.

We integrate \sysname into vLLM as an attention backend. 
On B200, \sysname accelerates decode attention by up to 1.50$\times$ over \trtllmgen using the same NVFP4 format, achieving up to 93\,\% of peak memory bandwidth.
In vLLM, it accelerates decoding steps by up to 1.23$\times$ across three models and improves end-to-end output throughput by 1.15$\times$ on a decode-heavy workload. Across the same three models, reasoning and long-context benchmarks show accuracy comparable to \trtllmgen's NVFP4 kernel. In summary, our contributions are as follows.

\par\vspace{2pt}\noindent\begin{minipage}{\columnwidth}\setlength{\leftmargini}{1.1em}
\begin{itemize}\setlength{\itemsep}{0pt}\setlength{\parsep}{0pt}\setlength{\parskip}{0pt}\setlength{\topsep}{0pt}
\item An analysis of the \trtllmgen decode attention kernel for NVFP4 KV caches that identifies dequantization dataflow and softmax's running maximum as the two bottlenecks.
\item A restructured attention formulation that removes both bottlenecks through mixed-precision MMAs and adaptive FP8 range scaling, retaining the same NVFP4 format with comparable accuracy.
\item \sysname, an optimized CUDA implementation integrated into vLLM that delivers up to 1.50$\times$ faster decode attention and 1.15$\times$ higher end-to-end output throughput on a decode-heavy workload.
\end{itemize}
\end{minipage}

\section{Background}
\label{sec:background}

\begin{table*}[t]
\caption{NVFP4 attention schemes in research and production systems, named by the bit widths of Q, K$\cdot$V and P or of their two MMAs.}
\label{tab:regimes}
\vskip 0.1in
\begin{center}
\begin{small}
\renewcommand{\arraystretch}{1.1}
\begin{tabular*}{\textwidth}{@{\extracolsep{\fill}}lcccc@{}}
\toprule
 & \textsc{Decode} & \renewcommand{\arraystretch}{1}\begin{tabular}[b]{@{}c@{}}\textsc{4-bit}\\\textsc{K$\cdot$V cache}\end{tabular} & \renewcommand{\arraystretch}{1}\begin{tabular}[b]{@{}c@{}}\textsc{Token-wise}\\\textsc{quantization}\end{tabular} & \renewcommand{\arraystretch}{1}\begin{tabular}[b]{@{}c@{}}\textsc{No per-element}\\\textsc{KV dequantization}\end{tabular} \\
\midrule
Q4$\cdot$KV4$\cdot$P4 prefill attention (SA3, Attn-QAT) & \xmark & --     & --     & --     \\
Q4$\cdot$KV4$\cdot$P4 decode attention (BitDecoding, SSA) & \cmark & \cmark & \xmark & \cmark \\
QK4$\cdot$PV8 attention (MpFA)                  & \cmark & \xmark & \cmark & \cmark \\
Q8$\cdot$KV4$\cdot$P8 decode attention (\trtllmgen, MSA) & \cmark & \cmark & \cmark & \xmark \\
\midrule
\sysname (Q8$\cdot$KV4$\cdot$P8)                & \cmark & \cmark & \cmark & \cmark \\
\bottomrule
\end{tabular*}
\end{small}
\end{center}
\vskip -0.2in
\end{table*}

\subsection{NVFP4 KV Caches}
\label{sec:bg-nvfp4}

On datacenter Blackwell GPUs, vLLM, SGLang and TensorRT-LLM support 4-bit KV caches in the NVFP4 format.
NVFP4 stores \eTwoM elements under two levels of scale, an \eFM block scale per 16 elements and an FP32 scale per tensor.
With these small blocks and fine-grained scales, NVFP4 is known to preserve accuracy well~\cite{nvidia2025nvfp4}.
\Cref{fig:cache-axes}a shows how the engines manage this cache.
Decoding is autoregressive, so each step produces a new key and value.
Token-wise quantization fits this nature because it needs only the new token~\cite{jia2026sawint4}.
The engines therefore quantize them token-wise in 16-element blocks along their channels and append them to the cache.

\subsection{Blackwell Tensor Cores}
\label{sec:bg-blackwell}

Datacenter Blackwell GPUs such as B200 and B300 have fifth-generation Tensor Cores that support FP8, FP6 and FP4 MMAs and block scaling, and these MMAs keep their operands and results out of the registers~\cite{nvidia2026ptx}.
The \texttt{tcgen05.mma} instruction runs any pair of these formats, including mixed-precision pairs such as FP8$\times$FP4, either without scales (\texttt{kind::f8f6f4}) or with one \ueEight scale per 32 elements (\texttt{kind::mxf8f6f4}).
NVFP4's \eFM scale per 16 elements is applied only by \texttt{kind::mxf4nvf4}, which requires \eTwoM on both operands.
However, the hardware applies block scales only along the MMA's reduction axis, so using them requires \emph{both} operands to be quantized along this axis.
Blackwell also introduces tensor memory (TMEM), a new on-chip memory dedicated to the Tensor Cores.
The MMA takes A only from TMEM or shared memory (SMEM) and B only from SMEM, and it accumulates its result in TMEM.

\subsection{NVFP4 Attention Schemes}
\label{sec:bg-attention}

In \cref{tab:regimes}, we classify attention with NVFP4 in research and production systems along two dimensions, the performance of decode attention and compatibility with serving engines.
For performance, we check whether a scheme keeps a 4-bit KV cache and whether it dequantizes each K and V.
For compatibility, we check whether it supports decode and quantizes the cache token-wise.

\begin{figure}[t]
\vskip 0.1in
\begin{center}
\centerline{\includegraphics[width=0.95\columnwidth]{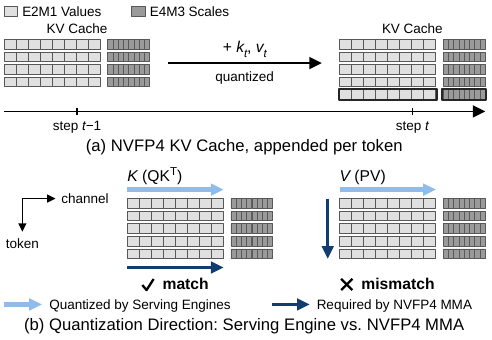}}
\caption{(a) Each decoding step quantizes the new key and value token-wise and appends them to the NVFP4 KV cache. (b) The NVFP4 MMA needs blocks along its reduction axis, which the cache matches for K in $QK^\top$ but not for V in $PV$.}
\label{fig:cache-axes}
\end{center}
\vskip -0.35in
\end{figure}

\paragraph{The MMA constraint in serving engines.}
Meeting both requirements is challenging because a block-scaled MMA needs both operands quantized along its reduction axis.
\Cref{fig:cache-axes}b shows that the engines' cache matches this axis for K in $QK^\top$ but not for V in $PV$.
The NVFP4 MMA also requires Q and P in NVFP4.
In our classification, a decode scheme that follows this rule lacks compatibility, and one avoiding it reads more bytes or dequantizes every K and V.

\paragraph{Q4$\cdot$KV4$\cdot$P4 prefill attention.}
This scheme targets prefill, which holds K and V for the whole sequence at once and can easily quantize V channel-wise as the MMA requires.
SageAttention3~\cite{zhang2025sageattention3} and Attn-QAT~\cite{zhang2026attnqat} quantize all attention operands to NVFP4 to fit the MMA constraint.
However, their kernels keep no KV cache and do not target decode.

\paragraph{Q4$\cdot$KV4$\cdot$P4 decode attention.}
This scheme keeps Q, K, P and V in NVFP4 so that both MMAs run in \texttt{kind::mxf4nvf4} and no K or V is dequantized.
It therefore lacks compatibility and needs a serving system co-designed to quantize V channel-wise, as BitDecoding~\cite{du2025bitdecoding} builds.
ScaleSearchAttention~\cite{gupta2026scalesearch} also reports that plain NVFP4 quantization of all four loses accuracy and that preserving accuracy requires techniques such as a mixed-precision KV cache and rotation.

\paragraph{QK4$\cdot$PV8 attention.}
This scheme runs $QK^\top$ in NVFP4 and $PV$ in FP8, as in MpFA~\cite{deng2026mpfa}.
In decode, it stores K in NVFP4 and V in FP8, so $PV$ needs neither an NVFP4 MMA nor a dequantized V and the cache stays token-wise for serving engines.
However, decode attention reads the entire KV cache at every step, so FP8 V fundamentally increases the bytes that each decoding step reads.\looseness=-1

\paragraph{Q8$\cdot$KV4$\cdot$P8 decode attention.}
Serving engines commonly deploy this scheme using the \trtllmgen kernel.
MiniMax Sparse Attention (MSA) recently introduced a sparse decode kernel that follows the same scheme~\cite{lai2026msa,minimax2026msa}.
These kernels dequantize K and V to FP8 for the $QK^\top$ and $PV$ MMAs, respectively~\cite{alvarez2025nvfp4kv}.
This preserves the memory-traffic benefits of a 4-bit token-wise KV cache but requires every K and V to be dequantized before computation.

\paragraph{Our proposed scheme.}
We adopt the Q8$\cdot$KV4$\cdot$P8 scheme used in production serving systems.
Our kernel preserves compatibility with the existing NVFP4 KV cache format, allowing integration into serving engines without changes to the stored 4-bit K's and V's.
Within this scheme, we eliminate per-element KV dequantization.

\section{Motivation}
\label{sec:motivation}
In this section, we examine why the reduction in KV cache traffic does not translate into proportional speedups for the \trtllmgen NVFP4 decode attention kernel on datacenter Blackwell GPUs.
Because \trtllmgen specializes this kernel for different head dimensions, query group sizes, page sizes, and batch sizes, we first analyze the structure shared across these variants.
We then identify the dominant costs and explain their underlying causes.

\subsection{Kernel Structure}
\label{sec:mot-structure}

\begin{figure}[t]
\vskip 0.1in
\begin{center}
\centerline{\includegraphics[width=\columnwidth]{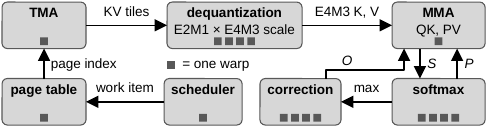}}
\caption{The 16 warps of \trtllmgen (NVFP4) form seven roles, and each arrow names what one role passes to the next.}
\label{fig:ref-roles}
\end{center}
\vskip -0.35in
\end{figure}

The kernel follows FlashAttention~\cite{dao2022flashattention} and streams the keys and values in 128-token tiles under online softmax~\cite{milakov2018online}.
Online softmax keeps a running maximum $m$, a running sum $\ell$ and an intermediate output $O$ for each query row.
With head dimension $d$, it updates them for each tile of scores $S=QK^\top/\sqrt{d}$ as
{\setlength{\abovedisplayskip}{5pt}\setlength{\abovedisplayshortskip}{5pt}%
\setlength{\belowdisplayskip}{5pt}\setlength{\belowdisplayshortskip}{5pt}\setlength{\jot}{2pt}%
\begin{align*}
m' &= \max\big(m,\,\mathrm{rowmax}(S)\big), &
P  &= e^{S-m'},\\
\ell' &= e^{m-m'}\,\ell+\mathrm{rowsum}(P), &
O' &= e^{m-m'}\,O+PV.
\end{align*}}

Each cooperative thread array (CTA) pipelines this tile loop through warp specialization~\cite{shah2024flashattention3,fa4}.
\Cref{fig:ref-roles} shows the seven roles of its 16 warps.
The scheduler warp fetches the next work item, and the page-table warp looks up each tile's page numbers in the paged KV cache~\cite{kwon2023vllm}.
The Tensor Memory Accelerator (TMA) warp issues copies that bring the keys, the values and their block scales into SMEM.
The MMA warp issues $QK^\top$ and $PV$ to the Tensor Cores in transposed form, as $KQ^\top$ and $V^\top P^\top$. Dequantization, softmax and correction are warpgroups that access TMEM.
Dequantization multiplies each \eTwoM value by its \eFM block scale and writes it to TMEM as an \eFM MMA operand.
K's FP32 per-tensor scale folds into the softmax scale and V's into the output.
Softmax computes $m'$, $P$ and $\ell$, and correction rescales $O$ when the maximum moves.\looseness=-1

The FP8 and BF16 kernels of \trtllmgen pipeline the same tile loop without a dequantization role, since their MMA reads the keys and values straight from SMEM.
They also run softmax on two warpgroups that alternate tiles.

\subsection{Why Reduced Memory Traffic Does Not Translate into Proportional Speedups}
\label{sec:mot-window}

\begin{figure}[t]
\vskip 0.1in
\begin{center}
\centerline{\includegraphics[width=\columnwidth]{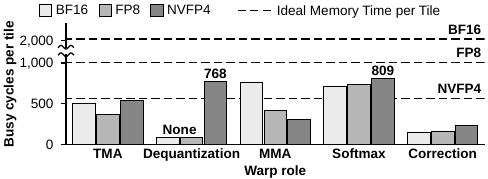}}
\caption{Busy cycles per tile of each warp role in \trtllmgen's BF16, FP8 and NVFP4 kernels in the setting of \cref{fig:lineage}. Dashed lines mark each format's memory time per tile, which assumes the 128 CTAs running at once split the 7.67\,TB/s peak bandwidth evenly. Cycles are counted at the SM clock each kernel reached.}
\label{fig:motivation}
\end{center}
\vskip -0.35in
\end{figure}

On B200, some roles cannot keep pace with the rate at which HBM can deliver the 4-bit KV cache, preventing decode attention from fully utilizing the available memory bandwidth.
To illustrate this mismatch, \cref{fig:motivation} compares two metrics.
The memory time per tile is the ideal time required to fetch one tile from HBM at peak bandwidth.
The busy time per tile is the time each role spends actively processing a tile, estimated from Nsight Compute's warp-state samples for each kernel.

For FP8 and BF16, every role's busy time per tile is shorter than the memory time per tile, and both kernels achieve near-peak memory bandwidth.
For NVFP4, however, the memory time per tile falls to 564 cycles, below the busy times of both dequantization and softmax.
Dequantization, a role unique to NVFP4 among these formats, takes less time per tile than an FP8 or BF16 memory transfer but more than an NVFP4 transfer.
Softmax performs roughly the same work per tile across all three formats, but NVFP4 leaves less time to complete it.
Moreover, NVFP4 assigns only one warpgroup to softmax, whereas FP8 and BF16 use two that alternate tiles.
Each of these can spend up to twice the memory time per tile without limiting throughput, while the single softmax warpgroup in NVFP4 must process each tile within one memory time.
Thus, the 4-bit KV cache both introduces dequantization work on the SMs and tightens the softmax processing budget, making SM computation the bottleneck.\looseness=-1

\subsection{Bottleneck Analysis}
\label{sec:mot-bottleneck}

\begin{figure}[t]
\vskip 0.1in
\begin{center}
\centerline{\includegraphics[width=\columnwidth]{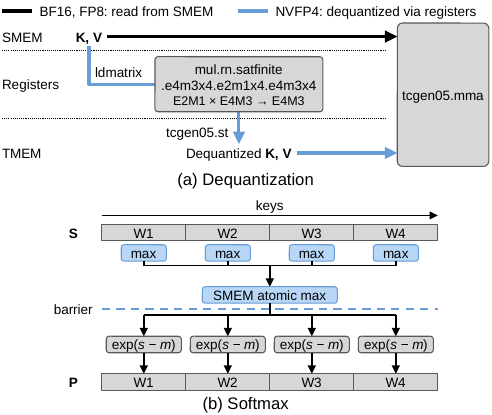}}
\caption{(a) Operand paths of FP8 and BF16 versus NVFP4 keys and values into the MMA. (b) The row-maximum reduction across the four softmax warps. Instruction names are the PTX instructions that compile to the SASS that Nsight Compute reports.}
\label{fig:bottleneck}
\end{center}
\vskip -0.35in
\end{figure}

Both dequantization and softmax take longer than the memory time per tile.
\Cref{fig:bottleneck} breaks down their busy times, revealing two underlying causes.

\paragraph{Observation 1: The cost of dequantization lies in its dataflow, not its arithmetic.}
\Cref{fig:bottleneck}a illustrates the operand paths into the MMA.
FP8 and BF16 keys and values pass directly from SMEM to the MMA.
In contrast, every NVFP4 tile passes through registers: the dequantization warps load it from SMEM, dequantize it, and write the result to TMEM.
The dequantization arithmetic itself is inexpensive.
A single fused instruction converts four \eTwoM elements, multiplied by an \eFM scale, to \eFM~\cite{nvidia2026ptx}.
Of the 232 instructions issued by a dequantization warp per tile, only 64 perform this arithmetic.
The remaining instructions move data and compute SMEM and TMEM addresses, making data movement and address calculation the dominant instruction overhead.
This SMEM-to-register-to-TMEM path is required by the current implementation because CUDA cores operate on registers, whereas the MMA consumes operands from SMEM and TMEM.

This overhead differs from that targeted by prior work.
The register-consuming MMA instructions used by prior kernels on A100 and H100 allow dequantized values to feed directly into the MMA without an additional memory write.
These works therefore focus primarily on optimizing dequantization arithmetic~\cite{lin2025qserve,frantar2025marlin,zhang2025turbomind}.
For example, QServe reduces the operations required to dequantize an INT4 KV cache from five to two per element.
The fused instruction in the \trtllmgen NVFP4 kernel further reduces the arithmetic instruction count to 0.25 per element, leaving data movement and address calculation as the dominant overhead.

\paragraph{Observation 2: The cost of softmax lies in its running maximum.}
\Cref{fig:bottleneck}b illustrates how softmax updates the running maximum.
Softmax subtracts this maximum from the scores before exponentiation to prevent overflow when computing $P$.
The $QK^\top$ MMA distributes the 128 scores in each row across 128 TMEM lanes.
Because each warp accesses only 32 of these lanes, each of the four softmax warps processes one quarter of every row.
Each warp first computes a local maximum using warp shuffles.
The four local maxima are then combined through an atomic max in SMEM, followed by a barrier that all four warps must reach before computing $P$.
These maximum-reduction and synchronization steps account for 36.6\,\% of softmax's busy time, compared with only 7.9\,\% for exponentiation.
Although they involve relatively few instructions, their dependency chain frequently stalls the warps.
The overhead also extends beyond the reduction: the current kernel rescales $\ell$ and synchronizes with the correction warpgroup for every tile, even when the maximum remains unchanged.

These observations motivate changes to the attention computation itself.
Per-element dequantization through CUDA cores requires the register-mediated data path, while conventional online softmax maintains a running maximum and the associated correction steps.
We therefore restructure both computations to remove these sources of overhead.

\section{\sysname}
\label{sec:design}

\subsection{Overview}
\label{sec:sm-overview}

\begin{figure*}[t]
\vskip 0.1in
\begin{center}
\centerline{\includegraphics[width=\textwidth]{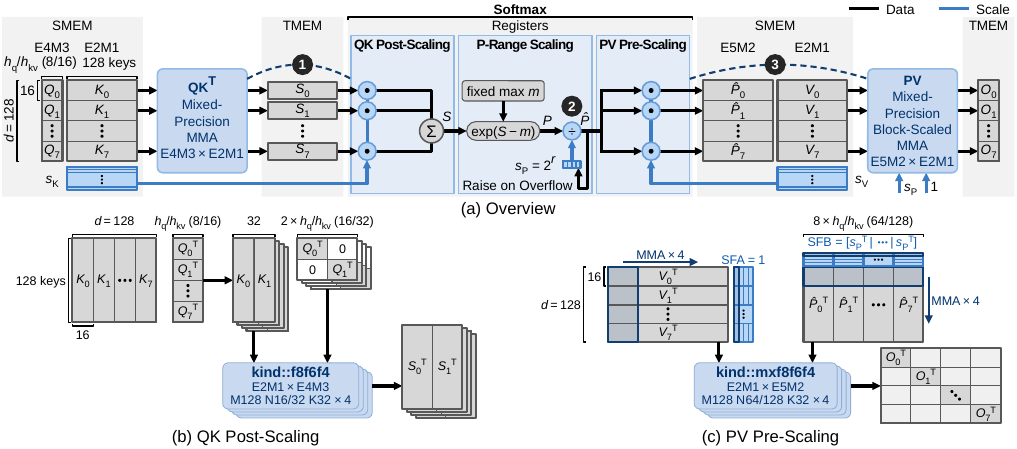}}
\caption{(a) One KV tile through \sysname. Two mixed-precision MMAs read the E2M1 $K$ and $V$ without dequantization, and only the scales move. (b) The $QK^\top$ MMA. (c) The $PV$ MMA. Because its $M$ is fixed at 128, head dimension 256 runs it twice.}
\label{fig:overview}
\end{center}
\vskip -0.35in
\end{figure*}

\sysname is a decode attention kernel for \nvfp KV caches.
It uses the same NVFP4 KV-cache format as \trtllmgen with FP8 queries and attention probabilities. \cref{fig:overview}a follows a KV tile through the kernel.
\sysname restructures attention around two designs, each addressing a bottleneck identified in the preceding analysis.

\paragraph{Design 1: Move the Scale, Not the Data.}
This design eliminates the data movement required for per-element dequantization.
\sysname feeds raw \eTwoM keys and values directly into mixed-precision MMAs.
Instead of dequantizing individual elements, it applies the K scales $s_K$ to the partial $QK^\top$ results at \circnum{1} and folds the V scales $s_V$ into the attention probabilities $P$ before $PV$ at \circnum{3}.
Both transformations are mathematically equivalent to per-element dequantization before the matrix products.

\paragraph{Design 2: Move the Scale, Not the Max.}
This design eliminates running-maximum updates in softmax.
\sysname fixes the maximum and introduces a power-of-two probability scale $s_P=2^r$.
It stores $P/s_P$ in FP8 and increases $s_P$ at \circnum{2} when the unscaled probabilities would overflow the representable range.
The $PV$ MMA restores $s_P$ through its block-scaling input.

\subsection{Move the Scale, Not the Data}
\label{sec:sm-kv}

\paragraph{Equivalence.}
Conventional per-element dequantization multiplies each 16-element block of $K$ and $V$ by its block scale, and this scale can be moved across the corresponding matrix products.
\begin{equation*}
\begin{aligned}
S_b &= Q_b\bigl(D_{K,b}K_b\bigr)^\top = \bigl(Q_bK_b^\top\bigr)D_{K,b}\\
O_b &= P\bigl(D_{V,b}V_b\bigr) = \bigl(PD_{V,b}\bigr)V_b
\end{aligned}
\end{equation*}
Here, $Q_b$ holds block $b$ of every query head, and $K_b$ and $V_b$ hold the stored \eTwoM block $b$ of every token.
$D_{K,b}=\operatorname{diag}(s_K[b])$ and $D_{V,b}=\operatorname{diag}(s_V[b])$ place the block-$b$ scales of $K$ and $V$ on the diagonal.
Complete attention scores $S$ are obtained by summing $S_b$ over all blocks.
The left-hand expressions explicitly dequantize $K$ and $V$, whereas \sysname evaluates the right-hand expressions with $K_b$ and $V_b$ entering the MMAs directly in E2M1.
Thus, it never materializes FP8 $K$ or $V$.
We refer to these transformations as \emph{QK post-scaling} and \emph{PV pre-scaling}.

\paragraph{QK post-scaling.}
As shown in \cref{fig:overview}b, this stage computes a separate $QK^\top$ partial result for each 16-element block on the Tensor Cores.
With an E2M1 operand, the \texttt{kind::f8f6f4} MMA has a reduction dimension of $K=32$, spanning two quantization blocks.
A standard MMA would sum their contributions, losing the separate partial results needed for post-scaling.
To keep them separate, we duplicate $Q$ along the MMA's $N$ axis: one half retains the first block and zeros out the second, while the other half does the reverse.
Each half includes the full query group, i.e., the query heads sharing one KV head~\cite{ainslie2023gqa}.
Padding the group to 8 or 16 heads yields an MMA $N$ dimension of 16 or 32.
After the MMA, the softmax warps load the FP32 partial results from TMEM, convert the corresponding per-token \eFM scales to FP32, and accumulate the scores $S$ using FMAs.

\paragraph{PV pre-scaling.}
This stage folds the V scales into $P$ before the MMA, as \cref{fig:overview}c shows.
Each output block $b$ needs its own copy of $P$ scaled by the V scales of block $b$; we call each such copy a flavor.
We represent each flavor in \eFiveM to accommodate the dynamic range introduced by the \eFM V scales.
To build a flavor, softmax converts $P$ and scales to FP16, multiplies them, and rounds the product once to \eFiveM.
The MMA then multiplies $V^\top$ by the flavors concatenated along its $N$ axis.
Only the diagonal blocks of the result are the desired output blocks.
We use the block-scaled \texttt{kind::mxf8f6f4} MMA so that its flavor-side block scale restores $s_P$.
The V-side block scale is fixed at 1.\looseness=-1

\begin{figure*}[t]
\vskip 0.1in
\begin{center}
\centerline{\includegraphics[width=\textwidth]{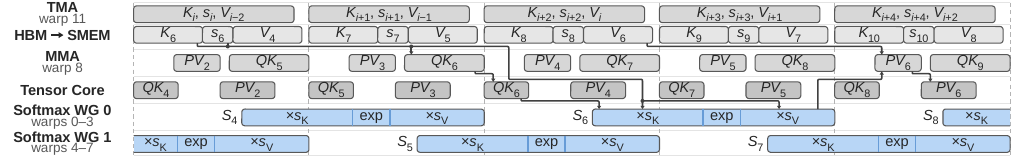}}
\caption{One CTA of \sysname for head dimension 128 and 8 query rows in its steady state, with boxes sized by measured time. Every role fits within a tile period, softmax because its two warpgroups take alternate tiles. TMA loads $K_i$ and its scales $s_i$ two tiles ahead of $V_{i-2}$, since $V$ is needed after softmax. Arrows trace tile~6's dependencies. The page-table and scheduler warps are omitted.}
\label{fig:gantt}
\end{center}
\vskip -0.35in
\end{figure*}

\paragraph{Trade-off.}
Eliminating the dequantization data path introduces two costs.
First, the Tensor Cores perform twice as much work for QK and eight times as much for PV.
This additional computation is affordable because Tensor Core utilization is low in decode attention. Under \trtllmgen, the Tensor Cores are busy only 12\,\% of the time (\cref{fig:ablation}b).
Second, applying the scales increases softmax work, particularly for larger query groups or head dimensions.
To offset this cost, we reassign the warps freed from dequantization to a second softmax warpgroup, allowing the two warpgroups to process alternating tiles (\cref{fig:gantt}).

\subsection{Move the Scale, Not the Max}
\label{sec:sm-softmax}

\begin{figure}[t]
\vskip 0.1in
\begin{center}
\centerline{\includegraphics[width=\columnwidth]{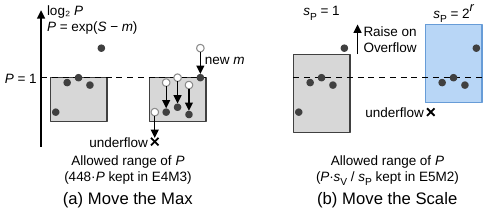}}
\caption{(a) A running maximum moves the values of $P$ into the range FP8 can represent, as in \trtllmgen. (b) P-range scaling moves the range to the values by raising $s_P=2^r$.}
\label{fig:scale-raise}
\end{center}
\vskip -0.35in
\end{figure}

\paragraph{Fixed maximum.}
Building on prior work~\cite{hong2024flashdecodingpp,vfa2026}, \sysname uses a fixed maximum $m$ to avoid the reductions and corrections required by online softmax.
It determines $m$ once per work item from the sink and most recent tokens, which often contain the highest attention scores~\cite{xiao2024streamingllm}.
Unlike an updated running maximum, however, a fixed $m$ does not guarantee that the exponentials remain within the representable range.
Because \sysname stores the product of $P$ and the \eFM V scales in \eFiveM, a score above $m$ can overflow this product.

\paragraph{P-range scaling.}
Rather than repeatedly shifting the probabilities into a fixed representable range, \sysname dynamically shifts the representable range to accommodate the probabilities, as illustrated in \cref{fig:scale-raise}.
It introduces a power-of-two scale $s_P=2^r$ and forms $\hat P=P/s_P$.
Because $s_P$ is a power of two, this scaling changes the exponent without introducing rounding in the scaling operation itself. 
PV pre-scaling constructs its FP8 flavors from $\hat P$ rather than $P$, and the $PV$ MMA restores $s_P$ using the \ueEight block scale of \texttt{kind::mxf8f6f4}.
Increasing $s_P$ therefore extends the effective probability range without updating $m$.

\sysname gives $s_P$ the granularity of the PV MMA's block scale, one power-of-two scale per 32 tokens of each query head.
These 32 tokens coincide with the 32 tokens that a softmax warp owns in each tile.
Each warp therefore holds one $s_P$ in registers for each query head in the group.
In every tile, each thread computes $P/s_P$ and the warp votes on whether any value could overflow the \eFiveM flavors.
If so, the warp increases $s_P$ until its largest $P/s_P$ is at most 1.

\paragraph{Accuracy and cost.}
P-range scaling preserves accuracy and performance.
The scale $s_P$ increases only when a token in the middle of the context scores substantially above the fixed maximum, $m$, which may occur mainly in retrieval tasks~\cite{kamradt2023niah}.
Such a token can dominate the attention output, making probabilities far below its value contribute little.
As \cref{fig:scale-raise} shows, running-maximum updates and P-range scaling both limit overflow, although they adjust different amounts and can exhibit different rounding and underflow behaviors.
In practice, each scale increase shifts the range upward by at least $2^{10}$, so the increases are infrequent and their measured overhead is negligible.
We evaluate accuracy and scaling frequency in \cref{tab:accuracy,tab:raise}.

\paragraph{Comparison with prior work.}
FlashDecoding++~\cite{hong2024flashdecodingpp} and VFA~\cite{vfa2026} both choose a fixed maximum before processing attention, setting a static representable range for $P$.
FlashDecoding++ calibrates the maximum for each model and recomputes softmax when a score exceeds it.
VFA supplements the sink and recent tokens with a precomputed estimate for high-scoring tokens elsewhere in the context.
In contrast, \sysname keeps $m$ fixed but adapts the range dynamically through $s_P$.
By using the MMA's block-scaling input for the FP8 probability operand, it handles scores that exceed the initial estimate without recomputing softmax or updating the maximum.

\subsection{Implementation Details}
\label{sec:impl}\label{sec:impl-cta}

\paragraph{Warps and steady loop.}
\Cref{fig:gantt} shows the kernel in its steady state.
Each CTA processes one work item, either one KV head of a request or one split of that head under split-KV.
It streams the keys and values in 128-token tiles.
Of its 12 warps, eight form two softmax warpgroups, while one warp each handles TMA, MMA, page-table lookup, and scheduling.
QK post-scaling and PV pre-scaling move the scaling into softmax, eliminating the dequantization role, while the fixed maximum eliminates the correction role.
The two softmax warpgroups process alternating tiles in a ping-pong schedule, as in FlashAttention-3~\citep{shah2024flashattention3}.
Because $m$ remains fixed, they do not require inter-warpgroup synchronization to update the maximum, and both accumulate into a shared FP32 output $O$ in TMEM.

\paragraph{Prologue and epilogue.}
Each work item determines its fixed maximum during the same attention pass.
The pipeline visits the sink and the most recent tile first. Each softmax warpgroup computes the maximum of one tile, and a single exchange establishes the shared $m$ without extra KV reads.
At the end of the pass, the two warpgroups combine their FP32 normalization sums $\ell$, and the first stores the normalized output $O/\ell$.
With split-KV, one split computes $m$, and the others wait until it is shared.
Because all splits share the same $m$, their FP32 partial outputs and normalization sums can be merged without maximum-based rescaling.

\begin{figure*}[t]
\vskip 0.1in
\begin{center}
\centerline{\includegraphics[width=\textwidth]{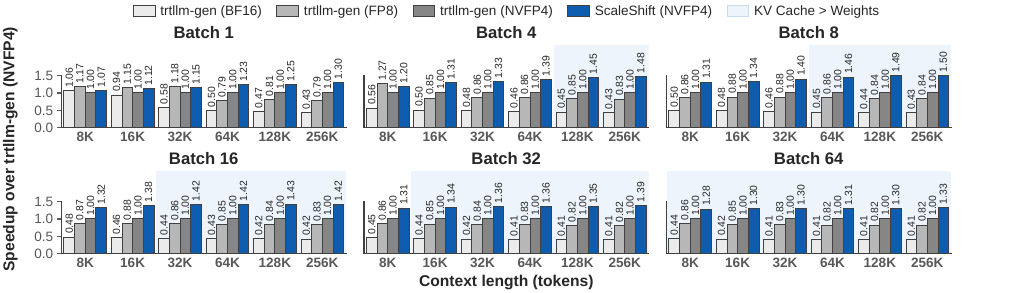}}
\caption{Speedup of \trtllmgen (BF16), \trtllmgen (FP8) and \sysname over \trtllmgen for one layer of decode attention with 32 query heads, 8 KV heads of dimension 128 and 32-token pages. The inputs never raise $s_P$. At batches 1 to 8, \trtllmgen (NVFP4) and \sysname split each work item across CTAs, which exchange data through global memory at batch 1 and through distributed shared memory at batches 4 and 8. From batch 16, both run as persistent kernels without a split. Shading marks where the 4-bit KV cache that a decoding step reads exceeds the BF16 weights of both Qwen3-8B and Llama-3.1-8B.}
\label{fig:kernel-sweep}
\end{center}
\vskip -0.35in
\end{figure*}

\paragraph{Specialization.}\label{sec:impl-batch}
We specialize \sysname for four configuration dimensions: query group size (8 or 16 heads), head dimension (128 or 256), page size, and whether a work item uses split-KV across CTAs~\citep{dao2023flashdecoding}.
Without a split, \sysname runs as a persistent kernel that keeps CTAs resident and dispatches work items through Cluster Launch Control~\citep{nvidia2026ptx}.
With a split, the number of splits decides whether the CTAs of a work item exchange data through distributed shared memory or global memory.

\section{Experiments}
\label{sec:eval}

\subsection{Experimental Setup}
\label{sec:eval-setup}

\paragraph{Hardware and baselines.}
All experiments run on one NVIDIA B200 with a peak memory bandwidth of 7.67\,TB/s, with the SM clock capped at 1965\,MHz.
The baseline is the \trtllmgen decode attention kernel for NVFP4 KV caches, which serving engines use on B200. \trtllmgen's FP8 and BF16 kernels serve as references.
For a fair comparison, \sysname runs with the same configuration as \trtllmgen in every setting, and its number of splits follows the rule that FlashInfer~\cite{ye2025flashinfer} applies to \trtllmgen.

\paragraph{Models.}
We evaluate Qwen3-8B, Qwen3-30B-A3B-FP8~\cite{yang2025qwen3} and Llama-3.1-8B~\cite{grattafiori2024llama3}.
They span two families, dense and mixture-of-experts architectures, and BF16 and FP8 weights.
All three fit on one B200 with room for long-context KV caches.
We use the Llama-3.1-8B checkpoint distilled from DeepSeek-R1~\cite{guo2025deepseekr1} so that all three are thinking models.

\paragraph{Benchmarks.}
The reasoning benchmarks MATH-500~\cite{lightman2024verify}, AIME25~\cite{aime2025}, GPQA-Diamond (GPQA-D)~\cite{rein2024gpqa} and LiveCodeBench v5 (LCB)~\cite{jain2025livecodebench} show whether errors of the 4-bit cache accumulate over long outputs.
The 13 RULER tasks~\cite{hsieh2024ruler} test retrieval and aggregation over long contexts and show whether our softmax design preserves accuracy.
We also use AIME25 to measure end-to-end throughput.
We run every benchmark with the prompts and graders of NeMo-Skills~\cite{nemoskills2025} in vLLM.

\paragraph{vLLM integration.}\label{sec:impl-engine}
We integrate \sysname into vLLM~\citep{kwon2023vllm} as a plugin attention backend.
Because the PV MMA reads $V^\top$ directly, our pages store $V$ transposed with the same NVFP4 values and scales.
We therefore ship the \sysname kernel with a cache writer kernel that writes this layout and a prefill gather kernel that converts it to FP8 for the existing prefill kernel.
Every vLLM experiment uses these kernels and CUDA graphs.

\begin{table*}[t]
\caption{Accuracy of three models with each decode kernel. Reasoning columns give pass@1 in percent with its standard error across runs. RULER columns give the mean over the 13 tasks at each context length. \textsc{Avg} averages the columns to its left in each group.}
\label{tab:accuracy}
\vskip 0.1in
\begin{center}
\begin{small}
\setlength{\tabcolsep}{2.6pt}\renewcommand{\arraystretch}{0.95}\setlength{\aboverulesep}{0.25ex}\setlength{\belowrulesep}{0.4ex}
\definecolor{oursblue}{HTML}{0E5CAF}\colorlet{nvfprow}{oursblue!10}
\begin{tabular}{@{}clccccccccccc@{}}
\toprule
 & & \multicolumn{5}{c}{\textsc{Reasoning}} & \multicolumn{6}{c}{\textsc{RULER}} \\
\cmidrule(lr){3-7}\cmidrule(lr){8-13}
\textsc{Model} & \textsc{Decode kernel} & \textsc{MATH-500} & \textsc{AIME25} & \textsc{GPQA-D} & \textsc{LCB v5} & \textsc{Avg} & 4K & 8K & 16K & 32K & 64K & \textsc{Avg} \\
\midrule
 & \trtllmgen (BF16) & 95.96{\scriptsize$\,\pm\,$0.16} & 67.60{\scriptsize$\,\pm\,$0.59} & 60.86{\scriptsize$\,\pm\,$0.60} & 58.49{\scriptsize$\,\pm\,$0.45} & 70.73 & 95.65 & 94.86 & 93.80 & 92.38 & 85.32 & 92.40 \\
 & \trtllmgen (FP8) & 96.18{\scriptsize$\,\pm\,$0.16} & 66.07{\scriptsize$\,\pm\,$0.72} & 60.30{\scriptsize$\,\pm\,$0.76} & 58.49{\scriptsize$\,\pm\,$0.76} & 70.26 & 95.25 & 94.49 & 93.78 & 92.53 & 82.84 & 91.78 \\
\rowcolor{nvfprow}\cellcolor{white} & \trtllmgen (NVFP4) & 95.76{\scriptsize$\,\pm\,$0.16} & 64.20{\scriptsize$\,\pm\,$0.80} & 56.87{\scriptsize$\,\pm\,$0.57} & 55.90{\scriptsize$\,\pm\,$0.78} & 68.18 & 94.97 & 94.09 & 92.76 & 89.00 & 79.99 & 90.16 \\
\rowcolor{nvfprow}\cellcolor{white}\multirow{-4}{*}{\rotatebox[origin=c]{90}{\footnotesize\bfseries\shortstack{Qwen3-\\8B}}} & \sysname (NVFP4) & 95.62{\scriptsize$\,\pm\,$0.15} & 64.80{\scriptsize$\,\pm\,$0.80} & 58.59{\scriptsize$\,\pm\,$0.64} & 56.33{\scriptsize$\,\pm\,$0.52} & 68.83 & 94.76 & 94.86 & 92.27 & 89.14 & 80.37 & 90.28 \\
\midrule
 & \trtllmgen (BF16) & 80.98{\scriptsize$\,\pm\,$0.65} & 35.07{\scriptsize$\,\pm\,$0.71} & 48.74{\scriptsize$\,\pm\,$0.79} & 39.16{\scriptsize$\,\pm\,$0.65} & 50.99 & 93.25 & 87.28 & 80.78 & 71.39 & 62.63 & 79.07 \\
 & \trtllmgen (FP8) & 80.70{\scriptsize$\,\pm\,$0.33} & 34.73{\scriptsize$\,\pm\,$0.62} & 48.48{\scriptsize$\,\pm\,$0.86} & 39.22{\scriptsize$\,\pm\,$0.46} & 50.78 & 93.00 & 86.97 & 80.08 & 69.91 & 62.11 & 78.41 \\
\rowcolor{nvfprow}\cellcolor{white} & \trtllmgen (NVFP4) & 81.06{\scriptsize$\,\pm\,$0.39} & 32.53{\scriptsize$\,\pm\,$0.73} & 46.67{\scriptsize$\,\pm\,$0.95} & 36.39{\scriptsize$\,\pm\,$0.36} & 49.16 & 92.13 & 85.20 & 75.70 & 65.57 & 57.94 & 75.31 \\
\rowcolor{nvfprow}\cellcolor{white}\multirow{-4}{*}{\rotatebox[origin=c]{90}{\footnotesize\bfseries\shortstack{Llama-\\3.1-8B}}} & \sysname (NVFP4) & 81.34{\scriptsize$\,\pm\,$0.40} & 33.00{\scriptsize$\,\pm\,$0.85} & 46.36{\scriptsize$\,\pm\,$0.69} & 36.63{\scriptsize$\,\pm\,$0.73} & 49.33 & 91.75 & 85.44 & 76.45 & 65.98 & 57.27 & 75.38 \\
\midrule
 & \trtllmgen (BF16) & 96.46{\scriptsize$\,\pm\,$0.15} & 71.87{\scriptsize$\,\pm\,$0.56} & 60.86{\scriptsize$\,\pm\,$0.55} & 64.58{\scriptsize$\,\pm\,$0.86} & 73.44 & 95.08 & 95.18 & 92.83 & 90.25 & 86.69 & 92.01 \\
 & \trtllmgen (FP8) & 96.78{\scriptsize$\,\pm\,$0.09} & 71.20{\scriptsize$\,\pm\,$0.59} & 61.67{\scriptsize$\,\pm\,$0.32} & 63.67{\scriptsize$\,\pm\,$0.56} & 73.33 & 95.13 & 94.75 & 92.94 & 89.56 & 84.82 & 91.44 \\
\rowcolor{nvfprow}\cellcolor{white} & \trtllmgen (NVFP4) & 96.48{\scriptsize$\,\pm\,$0.13} & 65.47{\scriptsize$\,\pm\,$0.63} & 59.90{\scriptsize$\,\pm\,$0.78} & 58.07{\scriptsize$\,\pm\,$0.43} & 69.98 & 94.37 & 93.53 & 90.91 & 81.62 & 73.24 & 86.73 \\
\rowcolor{nvfprow}\cellcolor{white}\multirow{-4}{*}{\rotatebox[origin=c]{90}{\footnotesize\bfseries\shortstack{Qwen3-\\30B-A3B-\\FP8}}} & \sysname (NVFP4) & 96.16{\scriptsize$\,\pm\,$0.17} & 67.13{\scriptsize$\,\pm\,$0.74} & 60.96{\scriptsize$\,\pm\,$0.53} & 58.92{\scriptsize$\,\pm\,$0.95} & 70.79 & 94.12 & 93.65 & 91.37 & 82.87 & 74.23 & 87.25 \\
\bottomrule
\end{tabular}
\end{small}
\end{center}
\vskip -0.2in
\end{table*}

\subsection{Kernel-Level Experiments}
\label{sec:eval-kernel}

\paragraph{Performance.}
\Cref{fig:kernel-sweep} shows the speedup of \trtllmgen (BF16), \trtllmgen (FP8) and \sysname over \trtllmgen (NVFP4).
We measure one layer of decode attention in the shape of the two 8B models.
Overall, \sysname matches or beats \trtllmgen (NVFP4) at every batch and context and is 1.33$\times$ faster in geometric mean.
Among these settings, the shaded regions mark where the NVFP4 KV cache of a batch exceeds the weights of the two 8B models.
Decode attention then reads most of the bytes of a decoding step and largely sets the end-to-end decoding speed.
In these regions, \sysname is 1.38$\times$ faster in geometric mean and up to 1.50$\times$.
Outside them, where decode attention matters less, \sysname is 1.27$\times$ faster in geometric mean.
In particular, at batch 1 with contexts up to 32K, the speedup drops to 1.07--1.15$\times$ because the fixed costs of each work item dominate and erase much of the gain in the steady loop.

\begin{figure}[t]
\vskip 0.1in
\begin{center}
\centerline{\includegraphics[width=\columnwidth]{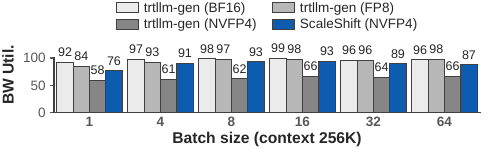}}
\caption{Bandwidth utilization of \trtllmgen (BF16), \trtllmgen (FP8), \trtllmgen (NVFP4) and \sysname at 256K for batches of 1 to 64. Bandwidth utilization is the KV bytes that a launch reads divided by its time in \cref{fig:kernel-sweep} and by the 7.67\,TB/s peak.}
\label{fig:kernel-bw}
\end{center}
\vskip -0.35in
\end{figure}

\paragraph{Bandwidth.}
\Cref{fig:kernel-bw} shows the bandwidth utilization at 256K.
For all batch sizes except 1, \trtllmgen's FP8 and BF16 kernels achieve 93--99\,\% utilization, whereas its NVFP4 kernel reaches only 61--66\,\%.
In contrast, \sysname raises NVFP4 bandwidth utilization to 87--93\,\%.
At batch 16, for example, bandwidth utilization increases from 66\,\% to 93\,\%, consistent with the 1.42$\times$ speedup in \cref{fig:kernel-sweep}.
\sysname thus approaches  the ideal speed limit that memory bandwidth allows, outperforming \trtllmgen's FP8 and BF16 kernels by factors nearly proportional to the reduction in memory traffic.

\paragraph{Other shapes.}
\Cref{tab:shapes} reports speedups with the query group size doubled to 16 heads, the head dimension doubled to 256, and both doubled.
\sysname maintains a 1.35--1.39$\times$ speedup with a head dimension of 256 and 1.34--1.47$\times$ with 16 query heads per group.
In contrast, the speedup drops to 1.22--1.26$\times$ when both are doubled.
Doubling either dimension doubles the number of scale multiplications per tile that softmax performs for QK post-scaling and PV pre-scaling.
Doubling both quadruples these multiplications while the KV-cache loads only double, so the softmax warps can no longer keep pace with the loads, reducing the speedup.

\begin{figure*}[t]
\vskip 0.1in
\begin{center}
\centerline{\includegraphics[width=\textwidth]{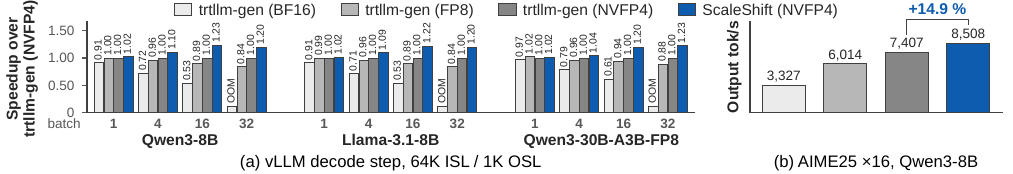}}
\caption{(a) Speedup of vLLM decoding steps over \trtllmgen (NVFP4) at 64K input and 1K output tokens for batches 1 to 32. OOM marks a KV cache that does not fit. (b) Output throughput of Qwen3-8B serving 480 requests at once, 16 for each AIME25 problem.}
\label{fig:e2e}
 \end{center}
\vskip -0.35in
\end{figure*}

\subsection{End-to-End Experiments}
\label{sec:eval-e2e}

\paragraph{Accuracy.}\label{sec:eval-accuracy}
The reasoning benchmarks decode up to 32,768 tokens with thinking enabled.
\begin{table}[t]
\caption{\sysname's speedup over \trtllmgen (NVFP4) at other shapes, at batch 32 with 8 KV heads and pages of 32 tokens.}
\label{tab:shapes}
\vskip 0.1in
\begin{center}
\begin{small}
\setlength{\tabcolsep}{3.5pt}
\begin{tabular}{ccccc}
\toprule
\textsc{Head dim} & \textsc{Query group} & 8K & 32K & 128K \\
\midrule
128 & 8  & 1.31 & 1.35 & 1.35 \\
128 & 16 & 1.34 & 1.46 & 1.47 \\
256 & 8  & 1.35 & 1.39 & 1.39 \\
256 & 16 & 1.22 & 1.26 & 1.25 \\
\bottomrule
\end{tabular}
\end{small}
\end{center}
\vskip -0.2in
\end{table}

We use each model's recommended sampling settings: temperature 0.6 and top-p 0.95, with top-k 20 for the Qwen3 models.
We report their pass@1 in percent, averaged over 50 runs for AIME25 and 10 runs for the other reasoning benchmarks.
We use more runs for AIME25 because it contains only 30 problems.
The RULER tasks instead run 100 prompts each at sequence lengths from 4K to 64K, using greedy decoding with thinking disabled, with YaRN~$\times$2~\cite{peng2024yarn} at 64K for the Qwen3 models.
\Cref{tab:accuracy} shows the results.
\sysname achieves accuracy comparable to \trtllmgen (NVFP4) on every benchmark, with no loss in average accuracy.
Both NVFP4 kernels still trail \trtllmgen's BF16 and FP8 kernels on nearly every benchmark.
The similar degradation observed with both kernels suggests that NVFP4 quantization is the primary source of the accuracy loss.

\paragraph{Decoding latency.}
\Cref{fig:e2e}a shows the speedup of vLLM decoding steps over \trtllmgen (NVFP4).
To measure decoding alone, we prefill random 64K-token prompts so that the timed runs hit the prefix cache.
Each request then decodes 1K tokens.
Under this setup, \sysname achieves 1.02--1.23$\times$ speedups.
The gain increases with batch size as decode attention accounts for a larger fraction of each step.
For instance, at batch 16 on Qwen3-8B, the decode attention accounts for 65\,\% of the step with \trtllmgen and runs 1.42$\times$ faster with \sysname, which caps the step at 1.24$\times$.
The measured 1.23$\times$ speedup shows that the kernel-level gain translates almost fully to the serving engine.

\paragraph{End-to-end throughput.}
\Cref{fig:e2e}b shows the output throughput of Qwen3-8B on AIME25, a decode-heavy workload with short prompts and long reasoning outputs.
\sysname delivers 1.15$\times$ the throughput of \trtllmgen (NVFP4).
Switching \trtllmgen from FP8 to the NVFP4 cache already improves throughput by 1.23$\times$, because the smaller cache allows the engine to batch more requests.
Beyond this capacity gain, \sysname also shortens each decoding step, further increasing throughput.

\subsection{Ablation Study}
\label{sec:eval-ablation}

\begin{figure}[t]
\vskip 0.1in
\begin{center}
\centerline{\includegraphics[width=\columnwidth]{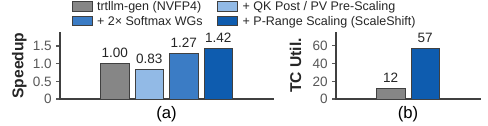}}
\caption{(a) Speedup over \trtllmgen (NVFP4) as each key component of \sysname is added on top of the previous ones. (b) Tensor Core utilization. Both at batch 16 and 256K tokens.}
\label{fig:ablation}
\end{center}
\vskip -0.35in
\end{figure}

\paragraph{Performance breakdown.}
We decompose \sysname into its key components and add them one at a time in \cref{fig:ablation}a.
QK post-scaling and PV pre-scaling initially reduce performance to 0.83$\times$ that of \trtllmgen, as eliminating the dequantization dataflow adds scale multiplications to softmax, which is already the bottleneck.
Repurposing the dequantization warps as a second softmax warpgroup relieves this bottleneck, bringing the speedup to 1.27$\times$.
Finally, P-range scaling removes the running-maximum computation from softmax, increasing the speedup to 1.42$\times$ and bringing \sysname close to the memory-bandwidth limit.

\begin{table}[t]
\caption{Work items that raise $s_P$ and the decode-attention time the raises add over a twin kernel that never raises $s_P$, on four RULER tasks with Qwen3-8B at batch 16 in vLLM.}
\label{tab:raise}
\vskip 0.1in
\begin{center}
\begin{small}
\setlength{\tabcolsep}{5pt}
\begin{tabular}{lcccccc}
\toprule
 & \multicolumn{3}{c}{\textsc{Items raising} $s_P$ (\%)} & \multicolumn{3}{c}{\textsc{Time added} (\%)} \\
\cmidrule(lr){2-4}\cmidrule(lr){5-7}
\textsc{Task} & 4K & 16K & 64K & 4K & 16K & 64K \\
\midrule
Multi-key 2 & 0.92 & 1.22 & 2.38 & 0.22 & 0.06 & 0.11 \\
Multi-key 3 & 0.90 & 1.33 & 1.81 & 0.75 & 0.18 & 0.26 \\
QA 1        & 0.28 & 0.36 & 0.96 & 0.16 & 0.09 & 0.04 \\
QA 2        & 0.17 & 0.43 & 0.87 & 0.01 & 0.02 & 0.01 \\
\bottomrule
\end{tabular}
\end{small}
\end{center}
\vskip -0.2in
\end{table}

\paragraph{Tensor Core utilization.}
QK post-scaling and PV pre-scaling can move work from dequantization onto the Tensor Cores because decode attention leaves the cores mostly idle.
Indeed, \cref{fig:ablation}b shows that \sysname increases Tensor Core utilization from only 12\,\% under \trtllmgen to 57\,\%.

\paragraph{P-range scaling in practice.}
$s_P$ increases only when a score in the middle of the context substantially exceeds $m$, as with a strongly retrieved key.
We therefore evaluate two types of RULER tasks, multi-key retrieval with strong keys and question answering.
\Cref{tab:raise} shows that multi-key retrieval increases $s_P$ in 0.9--2.4\,\% of work items, two to five times as often as question answering.
Although a single work item that increases $s_P$ can delay the entire launch, the measured slowdown is at most 0.75\,\% relative to an otherwise identical kernel that never increases $s_P$.
Thus, even under strong retrieval in a serving engine, scale increases remain rare and incur negligible overhead.

\section{Limitations}
\label{sec:limitations}

\sysname's softmax work grows with the query group size because every query head in a group adds its own scale multiplications.
This limitation has little impact on GQA models with groups of up to 8 query heads.
It is more pronounced for MLA~\citep{deepseekai2024deepseekv2}, where all query heads share a single latent KV head during decoding, effectively forming a much larger group.
Although \sysname does not currently support MLA, we expect its performance gains to be limited if extended to MLA under the current design.
Supporting larger groups requires a scaling mechanism whose softmax overhead does not grow with the query group size, which we leave to future work.

\section{Conclusion}
\label{sec:conclusion}

We find that decode attention over NVFP4 KV caches on datacenter Blackwell GPUs is limited not by memory bandwidth but by two SM-side costs: the dequantization dataflow and the running-maximum computation in softmax.
We present \sysname, which restructures attention to remove both bottlenecks.
It feeds raw FP4 keys and values into mixed-precision MMAs and applies the block scales to the per-block partial results and attention probabilities.
It also uses a fixed softmax maximum, adapting the representable FP8 range through a power-of-two scale instead of updating the maximum.
On B200, \sysname accelerates decode attention by up to 1.50$\times$ over \trtllmgen using the same NVFP4 format, achieving up to 93\,\% of peak memory bandwidth.
When integrated into vLLM, it delivers 1.15$\times$ higher end-to-end output throughput on a decode-heavy workload, with accuracy comparable to \trtllmgen's NVFP4 kernel.

\bibliography{references}
\bibliographystyle{mlsys2025}

\section*{AI Usage Disclosure}

The research ideas, the design of \sysname, the experimental methodology, the interpretation of the results and the claims of this paper are the authors' own.
We used Claude Code (Anthropic) as an AI assistant under the authors' direction for writing and editing, literature search, refining figures, assisting with experiments, and implementing and debugging code.
Our kernel was validated against reference outputs, every reported number comes from measurements on B200, and the authors take full responsibility for the content.

\end{document}